\documentclass[journal,comsoc]{IEEEtran}

\usepackage{amsmath,amssymb}
\usepackage{graphicx}
\usepackage{cite}
\usepackage{booktabs}
\usepackage{url}
\usepackage[nolist,nohyperlinks]{acronym}

\acrodef{AMC}{automatic modulation classification}
\acrodef{IQ}{in-phase and quadrature}
\acrodef{OTA}{over-the-air}
\acrodef{RF}{radio frequency}
\acrodef{RTF}{real-time factor}
\acrodef{SNR}{signal-to-noise ratio}

\begin{document}

\title{Sampling Rate Scaling in Automatic Modulation Classification}

\author{Andréa Joly, Ana Luísa Girio Berlingieri, and Leonardo S. Cardoso%
\thanks{Andréa Joly and Leonardo S. Cardoso are with Inria, INSA Lyon, CITI, UR3720, 69621 Villeurbanne, France (e-mail: andrea.joly@inria.fr; leonardo.cardoso@inria.fr).}
\thanks{Ana Lu\'isa Girio Berlingieri is with the Federal University of Technology -- Paran\'a (UTFPR), Brazil (e-mail: anaberlingieri@alunos.utfpr.edu.br).}%
\thanks{This work was supported by the French Defence Innovation Agency (Agence de l’innovation de défense - AID), Ministry of Armed Forces.}%
\thanks{Experiments presented in this work were carried out using the SLICES-RI/CorteXlab testbed.}%
\thanks{This work has been submitted to the IEEE for possible publication. Copyright may be transferred without notice, after which this version may no longer be accessible.}%
}

\maketitle

\begin{abstract}
Receiver oversampling increases the number of \ac{IQ} samples within a fixed observation interval. We compare a Transformer and a bidirectional Mamba for \ac{AMC} using paired \ac{OTA} recordings collected over four days. At sampling rates from 0.5 to 20~MS/s, Mamba achieves 56.9--58.4\% test accuracy, while Transformer accuracy ranges from 46.0\% to 53.7\%. Inference benchmarks cover sequence lengths from 250 to 10,000 tokens. The Transformer is faster on shorter sequences, while Mamba is faster at 10,000 tokens. Higher sampling rate shows no systematic accuracy gain, while inference latency depends on the architecture and sequence length.
\end{abstract}

\begin{IEEEkeywords}
automatic modulation classification, oversampling, sampling rate, sequence models, Mamba, Transformer, inference latency
\end{IEEEkeywords}

\acresetall

\section{Introduction}

\Ac{AMC} aims to identify the modulation class of a received \ac{RF} signal from its complex \ac{IQ} samples~\cite{xiao2022review}. Many \ac{AMC} benchmarks, based on synthetic datasets, assume that the transmitted signal has already been isolated. However, in non-cooperative environments, the bandwidth of the transmitted signal is generally unknown to the receiver. Consequently, a receiver needs to acquire a wider spectral region than the bandwidth occupied by the transmitted signal, resulting in oversampling.

For a fixed observation duration, increasing the sampling rate produces longer \ac{IQ} sequences without capturing additional symbols of the received signal. From a machine learning perspective, this finer representation may facilitate the extraction of discriminative patterns. But, it also increases the input length and may expose the model to additional out-of-band noise and interference.

Filtering and decimation can reduce the sampling rate before classification, but determining an appropriate rate remains an open question. The Nyquist-Shannon sampling theorem establishes the conditions for perfect signal reconstruction but provides no direct criterion for determining the sampling rate required for reliable modulation classification. It therefore remains unclear whether the additional samples provided by oversampling improve classification performance enough to justify their computational cost.

Longer sequences affect the computational cost of neural architectures differently. For a sequence of $N$ tokens with embedding dimension $d$, the computational complexity of a dense Transformer~\cite{vaswani2017attention} and Mamba~\cite{gu2024mamba} can be expressed as:
\begin{equation}
    \begin{aligned}
        C_{\mathrm{Transformer}} &= \mathcal{O}(N^2d + Nd^2),\\
        C_{\mathrm{Mamba}} &= \mathcal{O}(Nd^2),
    \end{aligned}
    \label{eq:complexity}
\end{equation}
where the complexity of Mamba assumes fixed model dimensions. Self-attention thus introduces a quadratic cost in sequence length, whereas Mamba scales linearly. However, lower theoretical complexity does not guarantee faster inference in practice: GPU parallelism, memory access patterns, and kernel efficiency also shape execution time, which makes empirical latency measurements essential.

Previous works have studied sampling-rate variations and sequence-length effects in \ac{AMC}. Bu \textit{et al.}~\cite{bu2020adversarial} proposed adversarial transfer learning to improve classification across sampling rates. Ramjee \textit{et al.}~\cite{9525144} investigated subsampling to reduce training cost while preserving classification performance. Moore \textit{et al.}~\cite{s22134706} studied recurrent classifiers on synthetic signals and reported lower accuracy at higher oversampling ratios, even when the number of observed symbols was fixed. Other works have focused on processing longer sequences efficiently. More recently, Zhang \textit{et al.}~\cite{zhang2024mamc} introduced a Mamba-based classifier to improve accuracy and computational efficiency on long input sequences. However, these studies do not jointly evaluate the impact of receiver oversampling on both classification accuracy and inference latency under fixed-duration \ac{OTA} observations.

In this paper, we investigate the impact of receiver oversampling on classification accuracy and inference latency, which, to the best of our knowledge, has not yet been addressed in the literature. We use paired representations of \ac{OTA} recordings collected over four days, with a fixed observation duration of 0.5~ms and sampling rates ranging from 0.5 to 20~MS/s. We compare a dense Transformer and a bidirectional Mamba with similar parameter counts, trained under the same protocol. Classification performance is evaluated on a held-out acquisition day, while batch-one inference latency is measured on a GPU. 

Our results show that increasing the sampling rate does not consistently improve the classification accuracy. Mamba achieves higher and more stable accuracy across the tested rates, while the Transformer provides lower inference latency on shorter sequences. At the longest tested sequence length, Mamba achieves lower inference latency. These results highlight the trade-off between classification performance and inference cost for both architectures.

\section{Experimental Setup}

\subsection{Sampling-Rate Scaling}

For a fixed observation duration $T_{\mathrm{obs}}$ and symbol rate $R_s$, the number of nominal symbol periods is
\begin{equation}
    N_{\mathrm{sym}} = R_s T_{\mathrm{obs}}.
    \label{eq:symbol_periods}
\end{equation}
At a sampling rate $f_s$, the number of complex samples is
\begin{equation}
    N = f_s T_{\mathrm{obs}} = \kappa N_{\mathrm{sym}},
    \qquad \kappa = \frac{f_s}{R_s},
    \label{eq:sampling}
\end{equation}
where $\kappa$ denotes the number of samples per symbol.

We consider $R_s=80$~ksym/s and $T_{\mathrm{obs}}=0.5$~ms, corresponding to 40 symbol periods per observation. Six sampling rates from 0.5 to 20~MS/s produce sequences of 250 to 10,000 complex \ac{IQ} samples, with one sample per token. Thus, the oversampling factor $\kappa$ ranges from 6.25 to 250 samples per symbol.

In CorteXforge, the pulse-shaping filter is configured with a roll-off factor $\alpha=0.35$. Thus, the nominal signal bandwidth is
\begin{equation}
    B_{\mathrm{sig}} = (1+\alpha)R_s = 108~\mathrm{kHz}.
    \label{eq:bandwidth}
\end{equation}

According to the Nyquist-Shannon sampling theorem, a band-limited signal can be reconstructed without aliasing when sampled at or above its Nyquist rate. For a complex baseband \ac{IQ} signal, this rate corresponds to its occupied bandwidth, $f_{\mathrm{Nyq}} = B_{\mathrm{sig}}$. Oversampling refers to sampling above this minimum rate. In our experiments, even the lowest sampling rate exceeds the Nyquist rate by a factor of approximately 4.6. Thus, all configurations operate in an oversampled regime.

\subsection{Paired Multi-Rate OTA Dataset}

The dataset was collected \ac{OTA} using CorteXforge~\cite{joly2026cortexforge} on the SLICES-RI/CorteXlab testbed~\cite{cortexlab}. Eight recordings were acquired over four days at a carrier frequency of 2.45~GHz. The dataset contains 12 modulation classes: OOK, 4/8ASK, BPSK/QPSK/8PSK/16PSK, and 16/32/64/128/256QAM. The annotated \ac{SNR} ranges from approximately -11 to 44~dB.

The original \ac{IQ} recordings were sampled at 20~MS/s. Each lower-rate representation was obtained from the complete annotated bursts using polyphase decimation with a Kaiser-windowed antialiasing FIR filter ($\beta=5$). For a decimation factor $D=20~\mathrm{MS/s}/f_s$, the filter uses $20D+1$ taps with a cut-off frequency of $f_s/2$. The 20~MS/s representation was retained without resampling. Nonoverlapping 0.5~ms windows were subsequently extracted, preserving the same physical observation intervals across all sampling rates. Each window was centered by removing its complex mean and normalized to unit root-mean-square magnitude.

The original \ac{SNR} annotations were retained across all sampling rates to ensure consistent \ac{SNR}-stratified comparisons between paired observations. These annotations do not perfectly reflect the effective \ac{SNR} after decimation, as antialiasing filtering may alter the noise power within the observed bandwidth.

The dataset was split by acquisition day, with two days for training, one for validation, and one for testing. This prevents observations from the same recording from appearing in different splits and allows evaluation on a separate acquisition day. The dataset contains 28,800 annotated bursts, from which nonoverlapping 0.5~ms observations are extracted. The resulting train, validation, and test sets contain 280,965, 140,807, and 140,269 windows, respectively.

\subsection{Models and Evaluation Protocol}

We compare a dense Transformer and a bidirectional Mamba with 134,988 and 132,172 parameters, respectively, chosen to have comparable parameter counts. Their architectural configurations are summarized in Table~\ref{tab:models}.

\begin{table}[htbp]
    \centering
    \caption{Model architecture configurations.}
    \label{tab:models}
    \footnotesize
    \begin{tabular}{@{}lcc@{}}
        \toprule
        Parameter & Transformer & Mamba \\
        \midrule
        Embedding dimension & 64 & 64 \\
        Sequence blocks & 4 & 4 \\
        Attention heads & 4 & -- \\
        Sequence processing & Noncausal & Bidirectional \\
        Positional encoding & Sinusoidal & -- \\
        Pooling & Global mean & Global mean \\
        Output classes & 12 & 12 \\
        Trainable parameters & 134,988 & 132,172 \\
        \bottomrule
    \end{tabular}
\end{table}

\begin{figure}[!t]
    \centering
    \includegraphics[width=\linewidth]{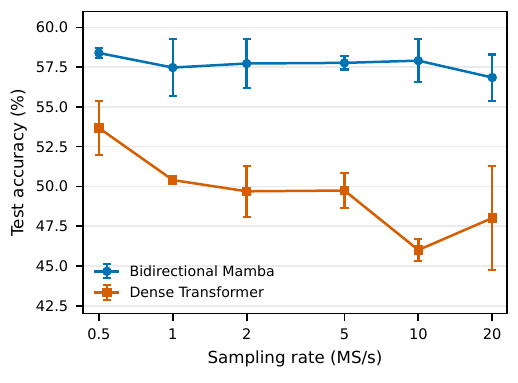}
    \caption{Test accuracy versus sampling rate.}
    \label{fig:accuracy}
\end{figure}

\begin{figure*}[htbp]
    \centering
    \includegraphics[width=1.0\textwidth]{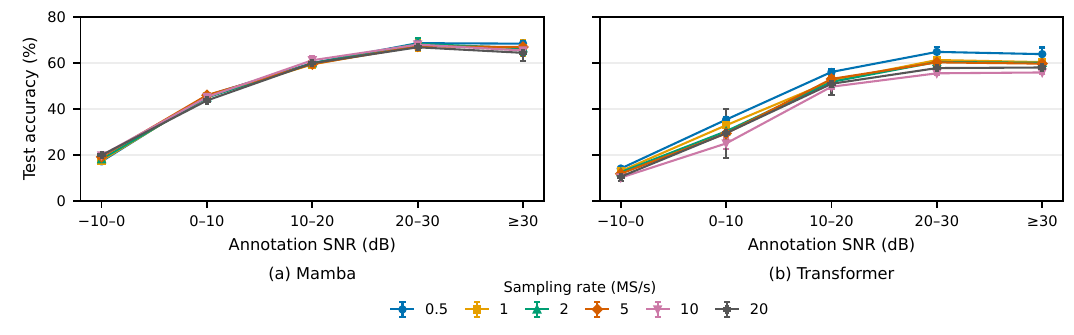}
    \caption{Test accuracy versus annotated \ac{SNR} for Mamba and Transformer.}
    \label{fig:accuracy_snr}
\end{figure*}

For each architecture and sampling rate, three models are trained using seeds 42, 43, and 44 on the same data split. Training uses 24,000 optimizer updates, with a batch size of 32, cross-entropy loss, weight decay of 0.01, and gradient clipping at 1.0. The learning rate follows a cosine schedule from $10^{-3}$ to $10^{-5}$. 

Validation accuracy, evaluated every 500 updates, stabilized before the end of training, although some long-sequence Transformer runs showed greater variability. No early stopping was applied. Checkpoints were selected using validation performance, and test accuracy is reported as mean and sample standard deviation over three seeds.

Inference latency is measured on an NVIDIA RTX 4000 Ada Generation Laptop GPU using BF16 autocast and a batch size of one. The Transformer uses PyTorch FlashAttention, while Mamba uses the fused fast path. For each selected checkpoint, 30 warm-up iterations are followed by 200 timed inference calls. Each call is timed with CUDA synchronization. The median (p50) and 95th percentile (p95) latencies are computed per checkpoint and reported as mean and sample standard deviation across three seeds. Inputs are already stored on the GPU, excluding data loading, preprocessing, and transfers from the measurements. To compare inference latency with the observation duration, we define the \ac{RTF} as

\begin{equation}
    \mathrm{RTF} = \frac{T_{\mathrm{inf}}}{T_{\mathrm{obs}}},
    \label{eq:rtf}
\end{equation}

where $T_{\mathrm{inf}}$ denotes inference latency. An $\mathrm{RTF}\leq 1$ indicates that model inference completes within the observation interval.

\section{Results and Discussion}

\subsection{Classification Performance}

Fig.~\ref{fig:accuracy} and Table~\ref{tab:performance} present the classification results across sampling rates. Results show no systematic accuracy gain as the sampling rate increases. Mamba remains relatively stable, with mean test accuracy between 56.85\% and 58.39\%. The Transformer achieves its highest accuracy at 0.5~MS/s (53.68\%) and its lowest at 10~MS/s (46.00\%), followed by a recovery at 20~MS/s (48.01\%). Mamba has higher mean accuracy at every tested rate.

\begin{table}[!t]
    \centering
    \caption{Test accuracy (mean $\pm$ SD over three seeds).}
    \label{tab:performance}
    \footnotesize
    \begin{tabular}{cccc}
    \toprule
    $f_s$ (MS/s) & $N$ & Mamba (\%) & Transformer (\%) \\
    \midrule
    0.5 & 250   & $58.39\pm0.32$ & $53.68\pm1.67$ \\
    1   & 500   & $57.47\pm1.80$ & $50.40\pm0.18$ \\
    2   & 1000  & $57.73\pm1.56$ & $49.69\pm1.59$ \\
    5   & 2500  & $57.77\pm0.42$ & $49.74\pm1.09$ \\
    10  & 5000  & $57.91\pm1.36$ & $46.00\pm0.67$ \\
    20  & 10000 & $56.85\pm1.45$ & $48.01\pm3.25$ \\
    \bottomrule
    \end{tabular}
\end{table}

The \ac{SNR}-stratified results in Fig.~\ref{fig:accuracy_snr} support the same overall conclusion. Accuracy varies strongly with \ac{SNR} for both architectures, but increasing the sampling rate does not consistently improve performance within the measured \ac{SNR} ranges. At high \ac{SNR}, both architectures show accuracy saturation, suggesting that classification errors are not only determined by noise level.

\subsection{Inference Cost}

\begin{figure}[!t]
    \centering
    \includegraphics[width=\linewidth]{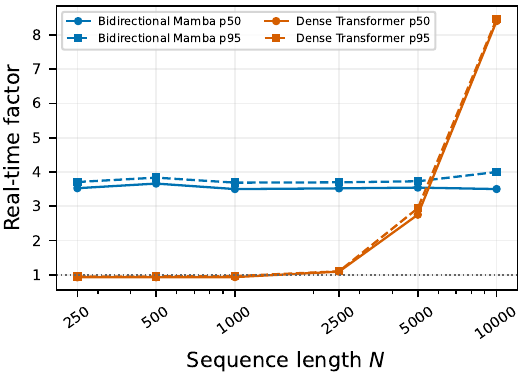}
    \caption{Inference \ac{RTF} versus sequence length.}
    \label{fig:latency}
\end{figure}

Fig.~\ref{fig:latency} shows how inference latency changes with sequence length. The Transformer has lower inference latency up to 5,000 tokens, despite the quadratic sequence-length term of dense attention. Above 5,000 tokens, the ordering reverses: median inference latency is 1.75~ms for Mamba and 4.20~ms for the Transformer. Mamba is therefore approximately 2.4 times faster at the longest tested sequence length. Transformer latency increases for longer sequences, whereas Mamba latency remains stable across the tested range. This behavior shows that Mamba's lower asymptotic complexity does not guarantee faster inference on short sequences. 

Although both architectures use optimized GPU implementations (FlashAttention~\cite{ICLR2024_98ed250b} for the Transformer and the fused fast path~\cite{gu2024mamba} for Mamba), their kernel efficiencies differ. We hypothesize that the Transformer's highly parallelized attention operations achieve better GPU utilization on shorter sequences, whereas Mamba's specialized scan operations become more advantageous as sequence length increases. This may explain the observed latency crossover, despite Mamba's lower asymptotic complexity.

With $T_{\mathrm{obs}}=0.5$~ms, the Transformer achieves $\mathrm{RTF}\leq1$ up to 2~MS/s, while Mamba exceeds this threshold at all tested rates. Despite its advantage on longer sequences, Mamba does not meet the considered inference deadline for the considered setup. These results highlight the difference between favorable computational scaling and real-time feasibility. Moreover, the measurements exclude preprocessing, data transfers, and receiver scheduling. They therefore characterize model inference rather than the latency of a complete receiver.

Although the paired observations cover the same transmitted waveform and observation interval, resampling affects more than sequence length. Antialiasing filtering rate can modify the noise and interference presented to the models. Consequently, the observed accuracy cannot be attributed only to sequence length. The different responses of Mamba and the Transformer to these changes remain unexplained.

Within the evaluated configurations, the lowest sampling rate achieves the highest observed mean accuracy for both architectures while requiring the fewest input samples. This suggests that decimation before classification can reduce sequence length without systematically degrading accuracy under the tested conditions. However, the benefit for a complete receiver must also account for the computational cost of filtering, resampling, and other receiver operations.

\section{Conclusion}

This letter studied the impact of receiver sampling rate on \ac{AMC} accuracy and inference latency, using fixed-duration \ac{OTA} observations. We found no consistent accuracy benefit from increasing the receiver sampling rate. On shorter sequences, while Mamba achieved higher accuracy, the Transformer offered lower inference latency and met the real-time deadline. These findings revealed an important trade-off: the receiver sampling rate should be chosen by considering both classification performance and inference constraints.

Despite the lower asymptotic complexity of Mamba, it was not consistently faster in practice. From a receiver-design perspective, these findings highlight the need to evaluate classification performance and inference latency jointly, and more particularly, to measure the complete receiver processing pipeline rather than relying solely on theoretical model complexity.

\bibliographystyle{IEEEtran}
\bibliography{references}

\end{document}